\documentclass[journal]{IEEEtran}
\usepackage[utf8]{inputenc}
\usepackage[T1]{fontenc}
\usepackage{newtxtext}

\usepackage{graphicx,array,amsmath}
\usepackage[hidelinks]{hyperref}

\begin{document}
\title{Classifying Dark Ships in Sentinel-1 Imagery: How Much Does the Image Add Beyond Length, and Does It Hold in New Waters?}
\author{Mousa~Shaya%
\thanks{M. Shaya is with Shaya Software and Systems LLC and with Arizona State University, Tempe, AZ, USA (e-mail: mshaya01.ml@gmail.com).}}
\maketitle
\begin{abstract}
Ships that switch off their AIS transponder (``dark'' ships) can only be typed from the image. We ask how much a Sentinel-1 image adds to the one cue that can be measured from it with no AIS at all: ship length. We use 197,701 AIS-matched chips of 16,098 vessels from ten US regions in 2024--2025, plus 2,995 vessels in Danish waters, and test Cargo vs.~Tanker. We split by vessel and hold out whole regions. Four results stand out. First, at 10 m pixel spacing most berthed ships cannot be found in the image (22\% are found within 50 m of land, 86\% beyond 300 m), so we evaluate open water only. Second, exact AIS length is a strong baseline partly because ships are built in series: 98.8\% of vessels share their exact length with another vessel, so a length model works partly as a design lookup. Third, when length is known only to about 10 m, as it would be for a dark ship, adding a CNN raises AUC from 81.3 to 92.4 within the training regions and from 76.5 to 85.0 on an untouched New York test. Fourth, this gain is fragile. In the untouched Chesapeake region, where most cargo ships were large vessels at anchor (likely bulk carriers), the image model fell to 65.8 AUC and adding it made the length model worse (\ensuremath{-}6.3). A post-hoc check suggests the model had learned that stopped ships are usually tankers, which holds in the training regions (54\% of stopped ships) but not in the test regions (14\%). On higher-resolution Umbra and Capella images the image matches length within one sensor and falls below it across sensors. We recommend held-out regions, per-region reporting and length baselines for any ship-typing claim. Code and data are public.
\end{abstract}

\section{Introduction}

Most commercial ships broadcast their identity, type, size and position through the Automatic Identification System (AIS). Ships that turn AIS off, or report false data, are a central concern for fisheries enforcement, sanctions monitoring and maritime security. A global satellite survey found that about three-quarters of industrial fishing vessels and about a quarter of transport and energy vessels are not publicly tracked \cite{paolo2024}. Synthetic aperture radar (SAR) sees these ships day and night through cloud, and the free Sentinel-1 mission images most coastal waters every few days. Detecting a dark ship is well studied. Saying \emph{what kind} of ship it is, from the image alone, is the harder question this paper addresses.

Published ship classifiers on Sentinel-1 report high accuracy, often 80--95\% on three-class tasks \cite{survey250311906}. Three features of the usual evaluation make these numbers hard to interpret for dark ships. (1) Most studies split chips at random, so the same vessel and the same port appear in training and test. (2) Some of the best results use AIS length or geometry at test time, which a dark ship does not provide \cite{jeon2021,chen2025temsc}. In TeMSC's own ablation, AIS geometry alone (89.0\%) beats the image alone (79.2\%) on OpenSARShip. (3) We found no study that tests on a held-out region; the cross-dataset tests we found did not transfer \cite{dechesne2019,awais2026}.

We therefore ask three plain questions:

\begin{enumerate}
\def\labelenumi{\arabic{enumi}.}

\item
  How much does the image add to length when length is known exactly (AIS) and when it is known only roughly, as it would be when measured from a 10 m image?
\item
  Does that gain hold in waters the model has never seen?
\item
  Where it fails, what did the model learn instead?
\end{enumerate}

We answer them for Cargo vs.~Tanker, the two largest commercial classes, on open water, with a vessel-disjoint design, ten US training regions, a one-time test on two untouched US regions and a transfer test to Denmark. A short section repeats the length comparison on 1 m Umbra and Capella images.

\textbf{Contributions.}

\begin{itemize}

\item
  A held-out-region evaluation of Sentinel-1 ship typing with length baselines, bootstrap confidence intervals and per-region reporting. The final test on New York and Chesapeake was run once, after the protocol was fixed.
\item
  Evidence that exact AIS length works partly as a design lookup (98.8\% of vessels share an exact length), and a coarse-length setting that matches what a dark-ship system can measure.
\item
  The finding that the image adds 8--11 AUC points over coarse length in familiar and in one new region, but reverses in another, with a diagnosis (an ``anchored ships are tankers'' cue) and examples.
\item
  A quantified harbour limit at 10 m, and a public dataset with harbour and visibility flags.
\end{itemize}

\section{Related Work}

\textbf{Datasets.} OpenSARShip \cite{huang2018} and OpenSARShip 2.0 contain Sentinel-1 chips labelled by AIS from a small number of busy ports, mainly in Asia. FUSAR-Ship \cite{hou2020} uses Gaofen-3 images. Both are used with random chip splits in most papers \cite{survey250311906}, so a port, and often a vessel, appears on both sides of the split.

\textbf{Use of AIS geometry.} Several of the strongest results combine the image with AIS length or length/breadth at test time \cite{jeon2021,chen2025temsc}. This is reasonable for fusing sensors when AIS is present, but it does not measure what the image provides for a dark ship.

\textbf{Vessel-disjoint and cross-region tests.} Chen et al.~\cite{chen2026} split by vessel and by scene within one coastal region. Dechesne et al.~\cite{dechesne2019} report that a model trained on their own European data did not transfer to OpenSARShip. Awais et al.~\cite{awais2026} transfer between FUSAR-Ship and OpenSARShip and find near-chance balanced accuracy (for example 33.3\% in one direction, at 64.5\% accuracy). In underwater acoustic ship classification, random partitioning of two public benchmarks overstates accuracy by 10--48 percentage points compared with a split that keeps each ship on one side \cite{uniqueship}. We did not find a held-out-region test with length baselines for Sentinel-1 ship type.

\textbf{Shortcut learning.} Models often use cues that correlate with the label in the training data but are not the object itself \cite{geirhos2020}. In SAR vehicle recognition, background clutter is a well-documented example \cite{schumacher2005,paper1}. Section 5 finds a related cue for ships.

\section{Data}

\subsection{Sentinel-1 chips and AIS matching (US)}

We used Sentinel-1 IW GRD scenes (VV and VH, 10 m pixel spacing, about 20 \ensuremath{\times} 22 m resolution) from January 2024 to December 2025 over ten US regions: Gulf of Mexico (three areas), Los Angeles, Puget Sound, Oregon, Hawaii, New England, New York and Chesapeake Bay; 3,649 scenes in total. AIS positions came from NOAA's national AIS archive. For each scene we took each vessel's AIS position nearest in time to the acquisition, kept vessels of at least 25 m (50 m in the first five regions), and cut a chip around the position. The result is 197,701 chips of 16,098 vessels.

Each chip used by the models is a 96 \ensuremath{\times} 96 pixel window (960 m) resized to 224 \ensuremath{\times} 224. The window is centred on the brightest point within a search radius that grows with ship speed and AIS time offset (15--150 px), because moving ships appear shifted along the azimuth direction. Chips are in radar geometry, not north-up.

\textbf{A mixed-product subset.} Of the 3,649 scenes, 152 in one Gulf of Mexico area are IW single-look complex (SLC) products, not GRD. Their chips (4,306, or 2.2\%; 2,027 of the 14,747 open-water training chips) were cut from detected SLC amplitude at native pixel spacing (about 2.3 m in range and 14 m in azimuth), without multilooking. They therefore look streaked and cover a different ground area (Figure 1, row 2, column 4). We found this only while preparing the figures. These chips are 65\% tankers, against 45\% for GRD chips, so they could in principle give the CNN a shortcut. They did not: on the 3,211 training vessels with no SLC chip, the CNN scores 89.0 AUC (89.3 overall), and it is weaker on vessels that have SLC chips (85.5). The New York, Chesapeake and Danish test data contain no SLC chips. The released dataset flags these chips.

\subsection{Labels}

Labels combine the AIS ship-type code with the Global Fishing Watch vessel database \cite{gfw} through a rule-based resolver. Length is never used to assign a type; it is only used to veto implausible ones (for example, a ``fishing'' vessel over 150 m). We use vessels labelled Cargo or Tanker at high or medium confidence (7,141 Cargo and 3,124 Tanker vessels in the full set). A check of 130 vessels against a commercial ship registry agreed for 128. Label noise therefore costs at most a few points and cannot explain the differences we report.

\subsection{Open water and the harbour limit}

At 10 m, a berthed ship is usually lost among piers, cranes and other ships. We measured this with two independent signals: distance from the AIS position to the OpenStreetMap coastline, and whether the window is free of clutter (a ``found'' rule: at most two bright local-contrast peaks in the 960 m window, where a peak is a pixel at least five times brighter than its 400 m surroundings). Sixty-two per cent of all chips lie within 50 m of land; of those, only 22\% contain a findable ship. Beyond 300 m from land, 86\% do. AIS navigation status agrees (moored ships: about 20\% found; at anchor: 66--90\%).

We therefore run every test on \textbf{open water}: chips more than 300 m from land that also pass the found rule. This keeps 22.8\% of US chips. The found rule rejects clutter but does not require a ship: 18\% of open-water Cargo and Tanker chips have no peak at all, because the ship is faint or lies outside the window. Dropping the vessels whose chips all lack a peak (356 of 4,366) changes the US internal AUC by at most 1.3 points (CNN 89.3 \ensuremath{\rightarrow} 90.6, length 91.9 \ensuremath{\rightarrow} 92.0) and the one-time test by at most 0.5, so we keep the simpler definition. Harbour ships are reported as a limit, not a result.

\textbf{Small vessels.} Fishing boats, tugs and most passenger vessels are too small for 10 m pixels. A 28 m fishing boat (the median in our data) spans about three pixels and less than two resolution cells. Even in open water, 46\% of fishing-vessel chips and 34\% of passenger-vessel chips (median 48 m) contain no bright peak, against 12\% for cargo ships and 18\% for tankers. We therefore do not attempt to classify these types from Sentinel-1. At this resolution they are hard to find, and a small bright target carries too little shape to type.

Figure 1 shows what the data look like.

\begin{figure*}[!t]
\centering
\includegraphics[width=0.9\textwidth]{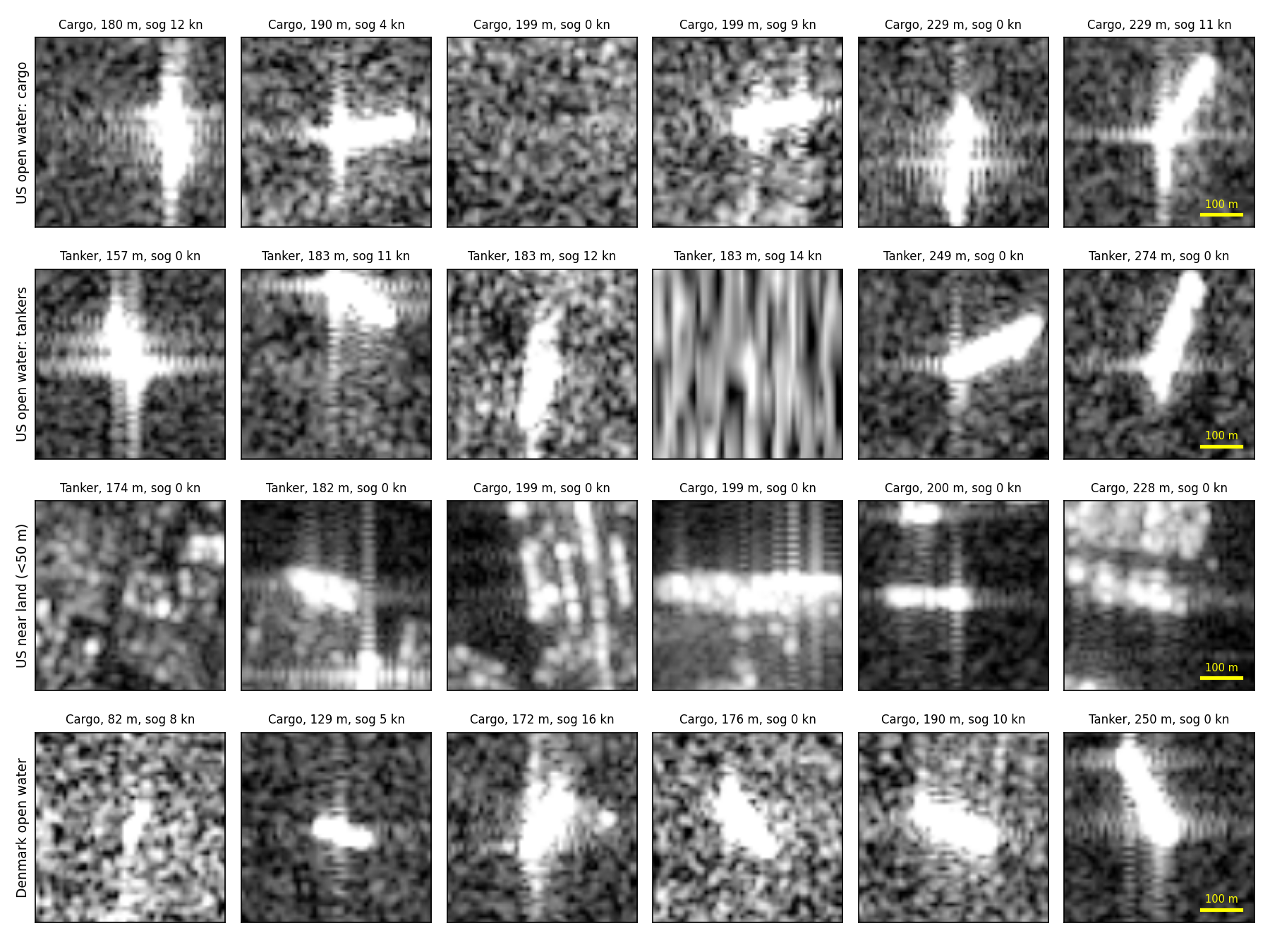}
\caption{\textbf{Sample Sentinel-1 chips (VV, dB).} Random vessels (one chip each, fixed seed, not selected by any model score), sorted by AIS length within each row. Shown is the centre 480 m of the 960 m model input; each chip is contrast-stretched on its own; yellow bar = 100 m; sog = AIS speed over ground. Rows 1--2: open-water cargo ships and tankers from the US training regions. Row 3: ships within 50 m of land, where piers, cranes and neighbouring ships make the target hard to isolate (Section 3.3). Row 4: Denmark open water. At this resolution a ship is a bright blob about 10--25 pixels long, often with a cross-shaped sidelobe pattern; length is visible, deck layout is not. Both odd panels are kept because the sample is random: row 2, column 4 is one of the SLC chips described in Section 3.1, and in row 1, column 3 the ship lies near the edge of the 960 m window, outside the centre crop shown (Section 8).}
\end{figure*}

\subsection{Splits}

\begin{table*}[!t]
\centering
\footnotesize
\parbox{0.9\textwidth}{\centering \textbf{Table 1.} Data used in the open-water Cargo vs.~Tanker tests.}\\[3pt]
\renewcommand{\arraystretch}{1.15}
\begin{tabular}{p{3.2cm}ccc}
\hline
\textbf{Set} & \textbf{Use} & \textbf{Chips} & \textbf{Vessels (Cargo / Tanker)} \\
\hline
US training regions (8 regions) & Training; vessel-disjoint 5-fold internal test & 14,747 & 4,366 (2,440 / 1,926) \\
New York + Chesapeake & \textbf{One-time test} & 3,242 & 1,728 (1,404 / 324) \\
Denmark & Internal test and US \ensuremath{\rightarrow} Denmark transfer & 2,989 & 1,847 (1,208 / 639) \\
\hline
\end{tabular}
\end{table*}

New York and Chesapeake vessels, and every chip of any vessel seen there, were held out from the start and never used for training, tuning or analysis until the single final run (Section 4.4). The protocol for that run was written down and approved before it started. No test vessel appears in the training set.

\subsection{Denmark}

Danish waters were added as a second continent with a different fleet: 50 Sentinel-1 scenes (March--August 2024) and AIS from the Danish Maritime Authority, processed in the same way (9,966 chips of 2,995 vessels). For the transfer test we drop the 96 Danish vessels that also appear in the US data.

\section{Methods and Results}

\subsection{Models and metrics}

\textbf{Image model.} ResNet-18 pretrained on ImageNet, input channels VV, VH, VV. AdamW (learning rate 3e-4, weight decay 0.05), one-cycle schedule, 10 epochs, batch size 64, class-weighted loss, random horizontal and vertical flips (no 90\ensuremath{^\circ} rotations, because the two image axes are range and azimuth). At most six chips per vessel are used per epoch so that frequent visitors do not dominate. At test time we average four flips, and a vessel's score is the mean over its chips. For the transfer and final tests we average three networks trained with different seeds.

\textbf{Length baselines.} A random forest (500 trees, minimum leaf 5, balanced classes) and a 5-nearest-neighbour classifier on AIS length.

\textbf{Coarse length.} To approximate a dark ship, we round AIS length to the nearest 10 m. This is a simplification: a length measured from a 10 m image has errors of a similar size, but also biases (bright ships look longer). We do not use length measured from the image in the main tests. In an earlier multi-class test on an external Sentinel-1 set, a length model built on image-measured length scored 24\% balanced accuracy, against 55\% with AIS length (chance 20\%), because bright ships, wakes and neighbouring vessels inflate the measured length. Rounding AIS length is therefore an optimistic stand-in for what a dark-ship system can measure, and the gains we report for the image over coarse length are, if anything, conservative.

\textbf{Image + length.} A second random forest takes the CNN's out-of-fold probability and the length. For the transfer and final tests it is fitted on the US out-of-fold predictions and applied unchanged.

\textbf{Metrics.} AUC and balanced accuracy at a 0.5 threshold, per vessel. 95\% confidence intervals come from 1,000 vessel bootstraps; differences between methods use paired bootstraps on the same vessels.

\subsection{Exact length is partly a design lookup}

Within the US training regions (vessel-disjoint 5-fold), the length random forest reaches 91.9 AUC and the CNN 89.3; the length model is significantly better (\ensuremath{-}2.6, CI \ensuremath{-}3.8 to \ensuremath{-}1.5). The length model's predicted tanker probability jumps up and down between neighbouring lengths (for example 0.01 at 210 m and 0.96 at 230 m). The reason is that ships are built in series to standard designs: 98.8\% of US vessels and 97.2\% of Danish vessels share their exact AIS length with at least one other vessel. A flexible model on exact length therefore partly recognises designs (183 m is a common product-tanker length; 229 m a common bulk carrier length). A dark-ship system cannot do this, because it can only measure length to within roughly a resolution cell.

Rounding length to 10 m confirms it: the length model drops from 92.2 to 81.3 AUC within the US regions, and from 86.1 to 78.5 in Denmark (Table 2).

\subsection{The image adds to length, most when length is coarse}

\begin{table*}[!t]
\centering
\footnotesize
\parbox{0.9\textwidth}{\centering \textbf{Table 2.} Open-water Cargo vs.~Tanker, AUC. Internal = vessel-disjoint 5-fold within the region; transfer = trained on US training regions, tested on Danish vessels never seen in the US. Paired difference vs.~the matching length model with 95\% CI.}\\[3pt]
\renewcommand{\arraystretch}{1.15}
\begin{tabular}{p{3.2cm}ccccc}
\hline
\textbf{Test} & \textbf{CNN} & \textbf{Length (exact)} & \textbf{Image + exact length} & \textbf{Length (10 m)} & \textbf{Image + 10 m length} \\
\hline
US internal (4,366 vessels) & 89.3 & 92.2 & 95.1 (+3.0, 2.2 to 3.7) & 81.3 & 92.4 (+11.1, 9.9 to 12.3) \\
Denmark internal (1,847) & 76.2 & 86.1 & 85.5 (\ensuremath{-}0.6, \ensuremath{-}2.3 to 0.9) & 78.5 & 81.5 (+3.0, 1.1 to 4.8) \\
US \ensuremath{\rightarrow} Denmark (1,751) & 79.9 & 77.6 & 82.8 (+5.2, 3.5 to 6.8) & 73.6 & 79.9 (+6.4, 4.7 to 8.0) \\
\hline
\end{tabular}
\end{table*}

\emph{(Numbers from the leaf-5 sensitivity run, which refits the length models inside the same folds; the first run gave 91.9 / 95.6 for US exact length / combined. The ordering and the significance are the same in both. Results with a minimum leaf size of 50 are also the same in direction: +3.0 to +4.7 with exact length, +3.7 to +13.3 with 10 m length.)}

Three points follow. The image carries type information that length does not: adding it helps in every setting except Denmark with exact length, where the Danish training set is small and the CNN is weak (76.2). The gain is largest when length is coarse, which is the dark-ship case. And under transfer to Denmark the CNN alone holds up better than length (79.9 vs.~77.6), because the length rule is tied to the US fleet (Section 4.5).

\subsection{One-time test on New York and Chesapeake}

\begin{table*}[!t]
\centering
\footnotesize
\parbox{0.9\textwidth}{\centering \textbf{Table 3.} One-time test, open water, AUC with 95\% CI. All models trained on the US training regions only. Pooled = both regions together.}\\[3pt]
\renewcommand{\arraystretch}{1.15}
\begin{tabular}{p{3.2cm}ccc}
\hline
\textbf{Method} & \textbf{New York (419 vessels, 265 tankers)} & \textbf{Chesapeake (1,309 vessels, 59 tankers)} & \textbf{Pooled (1,728)} \\
\hline
CNN & 83.1 (78.9--86.9) & 65.8 (58.6--73.0) & 65.0 \\
Length, exact & 91.3 (88.0--94.0) & 81.4 (75.8--86.7) & 90.1 \\
Image + exact length & 91.2 (88.3--93.9) & 75.9 (70.4--81.7) & 82.2 \\
Length, 10 m & 76.5 (71.2--81.4) & 74.4 (67.9--80.6) & 81.0 \\
Image + 10 m length & \textbf{85.0 (81.2--88.4)} & 68.0 (62.9--73.6) & 71.4 \\
\hline
\end{tabular}
\end{table*}

Paired differences (image + length minus length): New York +0.0 (\ensuremath{-}3.0 to 3.0) with exact length and \textbf{+8.5 (3.5 to 13.6)} with 10 m length; Chesapeake \textbf{\ensuremath{-}5.4 (\ensuremath{-}11.4 to 0.0)} and \textbf{\ensuremath{-}6.3 (\ensuremath{-}11.8 to \ensuremath{-}1.2)}.

New York behaves like the training regions: the image adds nothing to exact length but adds 8.5 points to coarse length. Chesapeake does not: the image model is weak, and adding it to length makes results worse with either form of length.

\textbf{Pooling hides both results.} The pooled CNN AUC (65.0) is below its AUC in either region alone. The CNN's average tanker probability for cargo ships is 0.49 in Chesapeake against 0.24 in New York, so pooled scores mix two differently shifted scales. Per-region reporting is necessary.

\subsection{Why length transfers poorly to Denmark}

Danish waters carry shorter ships. Median cargo length is 134 m in Denmark against 199 m in the US training regions, and 33\% of Danish cargo ships are under 100 m (US: 10\%). Median tanker length is 183 m against 226 m. In the US training data only 0.2\% of tankers are under 100 m, so the US length rule calls every ship under about 100 m cargo; the 10\% of Danish tankers in that range are all misclassified, and several length bands between 120 and 180 m flip. A length rule is a description of a particular fleet.

\section{What Did the Image Model Learn in Chesapeake? (post-hoc)}

This section was done after the one-time test and changes none of its numbers.

\textbf{The fleet differs.} Chesapeake cargo ships are large (median 225 m, a common bulk-carrier size; AIS does not say which cargo type), consistent with the region's coal export trade through Baltimore and Hampton Roads, the main US coal export ports \cite{eia2024}, and 64\% of them were stopped (speed of 1 knot or less), at anchor waiting for a berth.

\textbf{Motion is a hidden cue.} In the US training regions, 54\% of stopped open-water ships are tankers (for example Gulf anchorages and transfer areas). In the test regions only 14\% are. The CNN's mean tanker probability for Chesapeake cargo is 0.54 when the ship is stopped and 0.33--0.40 when it is moving. Motion is visible in SAR: moving ships show wakes and an azimuth shift or smear. The model appears to have learned, in part, ``stopped ship \ensuremath{\rightarrow} tanker'', which is a fact about anchorages in the training regions, not about ships.

\textbf{What the misclassified ships look like.} Figure 2 shows Chesapeake cargo ships with the highest and lowest tanker scores, Chesapeake tankers, and New York ships. Cargo ships called tankers are mostly compact, clean bright hulls without the cross-shaped sidelobes that very bright structures produce. Bulk carriers have low, flat decks like tankers. The sidelobe cross is the sensor's point-spread response to a strong reflector (the radar analogue of diffraction spikes on a bright star), so it is partly an instrument signature rather than a ship property. A random sample (Figure 3) shows such crosses in all regions at similar rates, so they are not specific to New York. A simple automatic sidelobe score did not reproduce the visual impression (correlation with the CNN score about 0.1, on contrast-stretched chips), so we report it as an observation only.

\begin{figure*}[!t]
\centering
\includegraphics[width=0.9\textwidth]{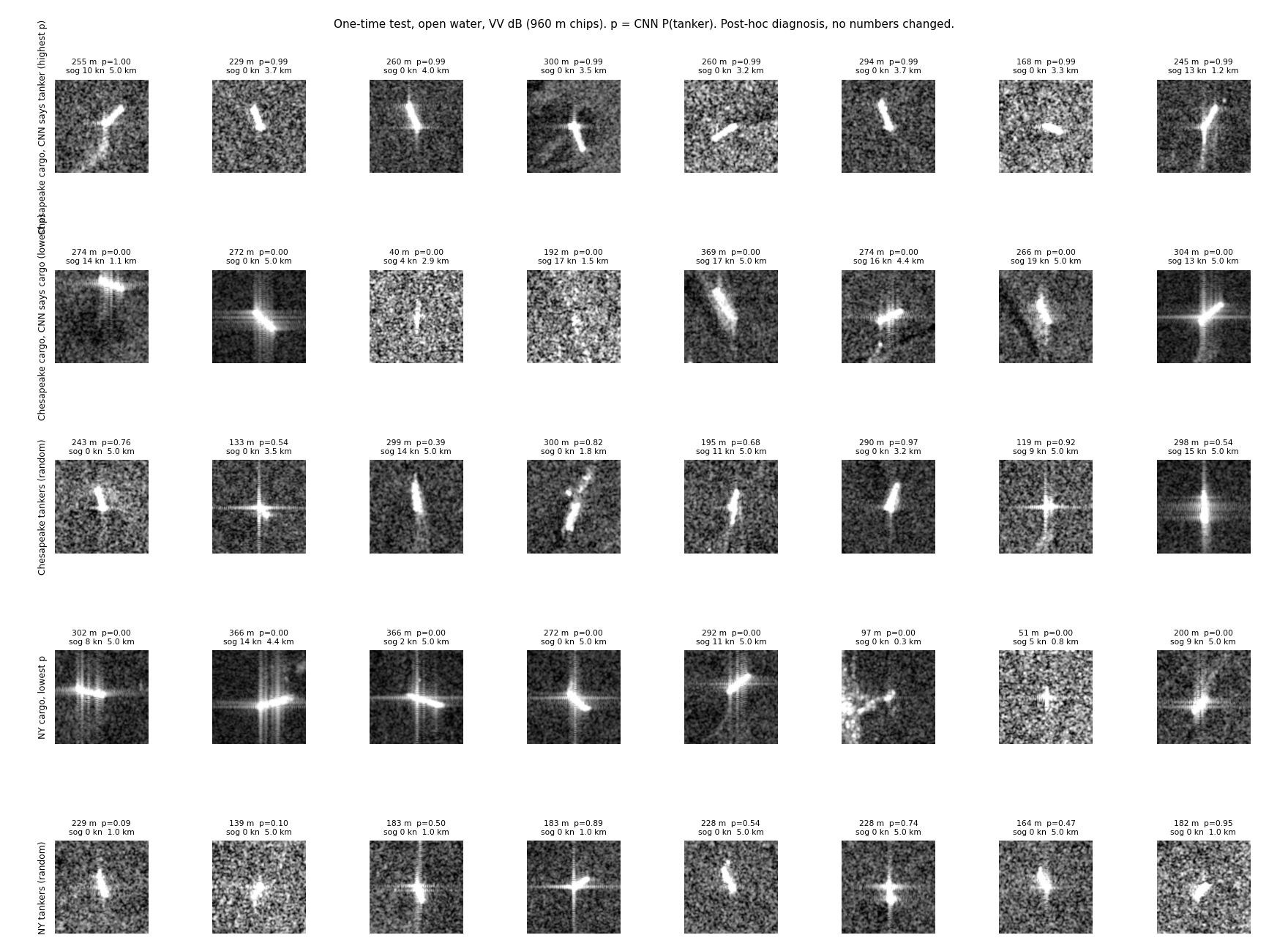}
\caption{\textbf{One-time test ships, open water (post-hoc).} Each panel: AIS length, CNN tanker score p, speed (kn) and distance from land (km). Rows 1, 2 and 4 are \textbf{selected by score} (Chesapeake cargo with the highest and lowest p; New York cargo with the lowest p), so they show extremes, not typical ships. Rows 3 and 5 are random tankers. Full 960 m chips.}
\end{figure*}

\begin{figure*}[!t]
\centering
\includegraphics[width=0.9\textwidth]{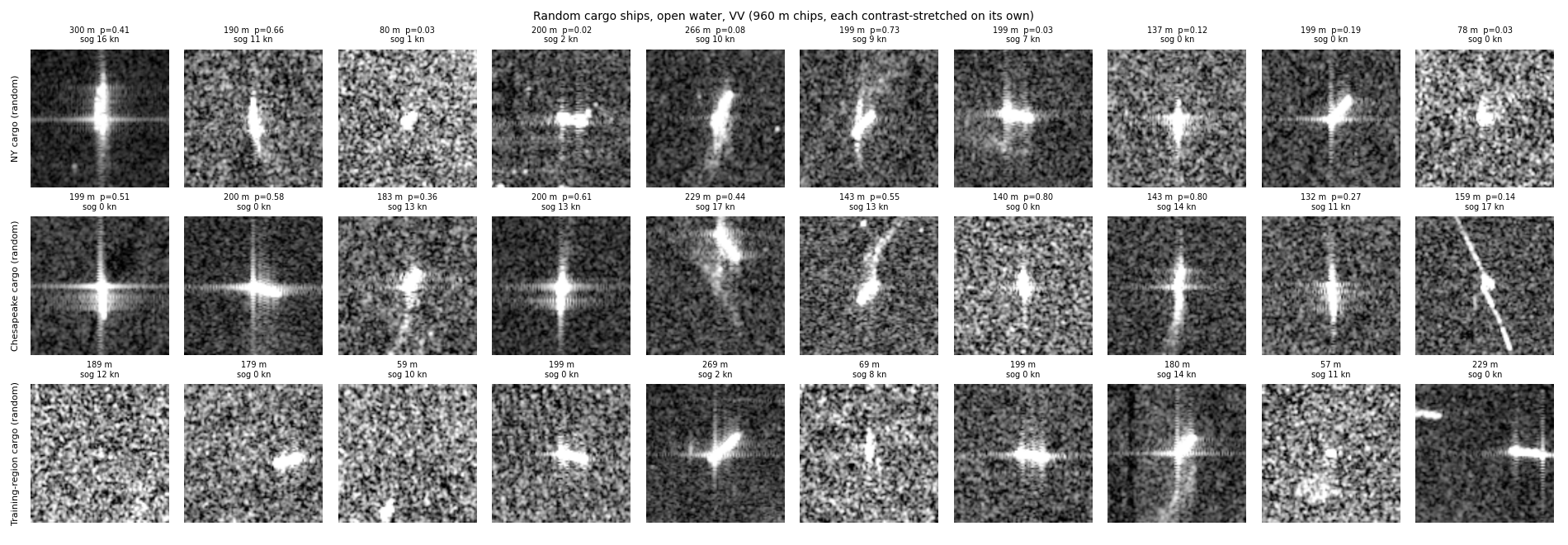}
\caption{\textbf{Random cargo ships (not selected by score)} from New York, Chesapeake and the training regions, open water. Sidelobe crosses appear in all three groups.}
\end{figure*}

\section{Higher Resolution: Umbra and Capella}

We repeated the length comparison on 1 m images from the Umbra and Capella open-data programmes, matched to AIS in the same way and resampled to a north-up 1 m grid (Cargo vs.~Tanker).

\begin{itemize}

\item
  \textbf{Within one sensor} (Umbra, US ports, 539 vessels, 67 tankers, vessel-disjoint 5-fold): the CNN at 2 m reaches 95.2 AUC against 92.7 for exact length (+2.5, \ensuremath{-}1.3 to 6.1, not significant). Degrading the images to 20 m gives 92.0, about equal to length.
\item
  \textbf{Same sensor, new port} (Umbra Melbourne, 67 vessels, 9 tankers): CNN about 90 against 76 for length, but with nine tankers the difference is not significant (+14, \ensuremath{-}19 to +42).
\item
  \textbf{New sensor} (US Umbra \ensuremath{\rightarrow} Capella, 92 vessels, 31 tankers): the CNN is significantly worse than length at 2 m (\ensuremath{-}12.9 AUC raw, \ensuremath{-}21.4 after intensity matching), while length transfers (86.5).
\end{itemize}

Most of these chips are in ports (only 7\% of US Umbra vessels are in open water), so the harbour caveat of Section 3.3 applies, and port surroundings may carry type information (tankers berth at tank farms). Higher resolution does not change the main pattern: the image matches or slightly exceeds length within one sensor and does not transfer across sensors, while length does.

Figure 4 shows what resolution buys. At 1--2 m, deck structure (hatches, cranes, pipe runs, the superstructure) is visible; at 10--20 m, the Sentinel-1 scale, the same ships reduce to bright shapes whose main readable property is length.

\begin{figure*}[!t]
\centering
\includegraphics[width=0.9\textwidth]{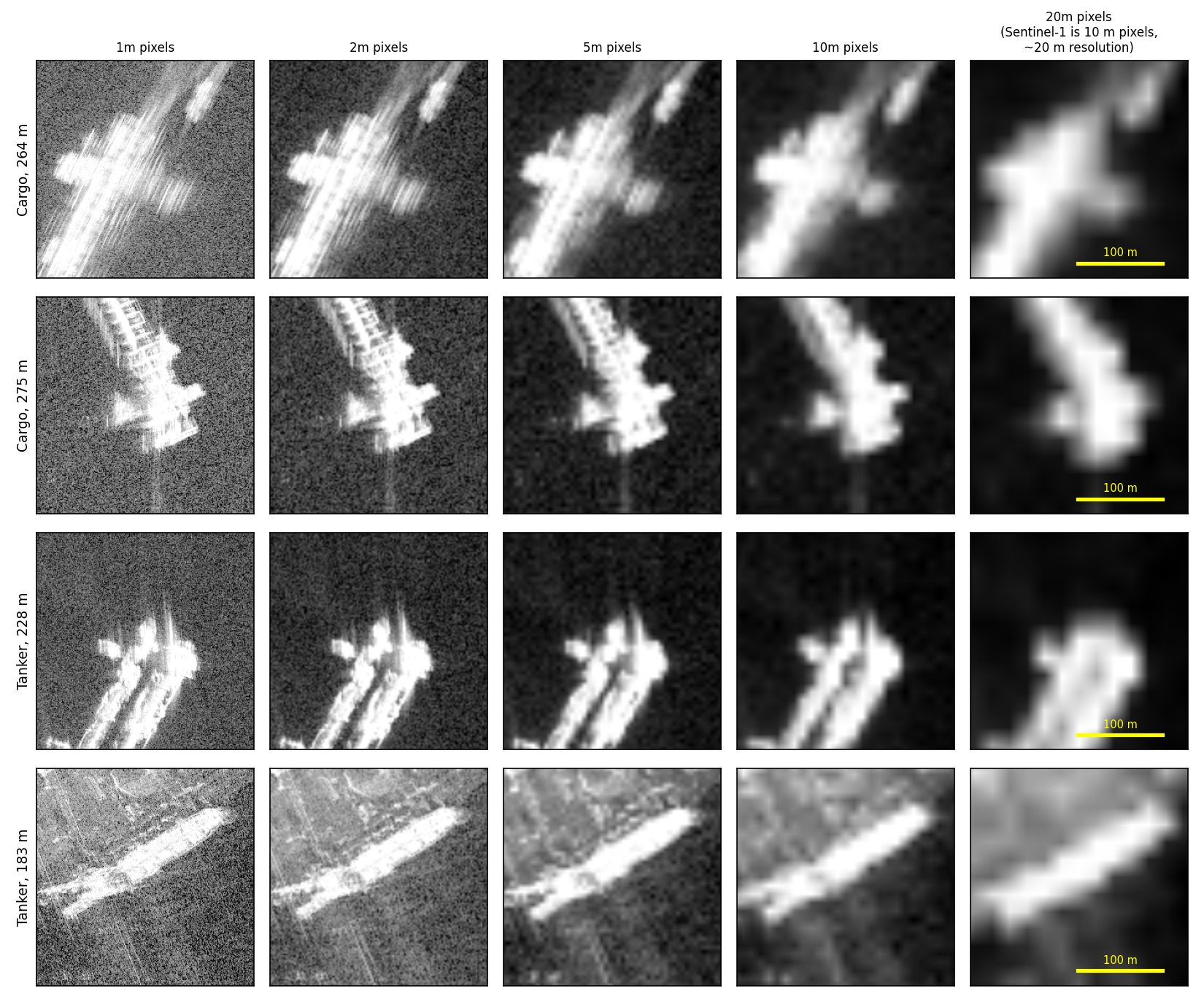}
\caption{\textbf{The same Umbra ships at 1, 2, 5, 10 and 20 m pixels} (256 m north-up windows, each contrast-stretched on its own; yellow bar = 100 m). Ships \textbf{chosen for clarity}, not at random (random draws were mostly crowded berths). Row 3 shows two hulls side by side.}
\end{figure*}

The ships in Figure 4 were chosen because they are easy to see. Figure 5 shows what a random draw looks like. Most cargo ships sit at crowded berths beside cranes, containers and other hulls, where even at 1 m it is often unclear which bright structure is the ship. Tankers more often lie alone at an isolated berth or at anchor. This difference in surroundings is itself a type cue that a CNN can use, and it is one reason why within-sensor results at high resolution should be read with care.

\begin{figure*}[!t]
\centering
\includegraphics[width=0.9\textwidth]{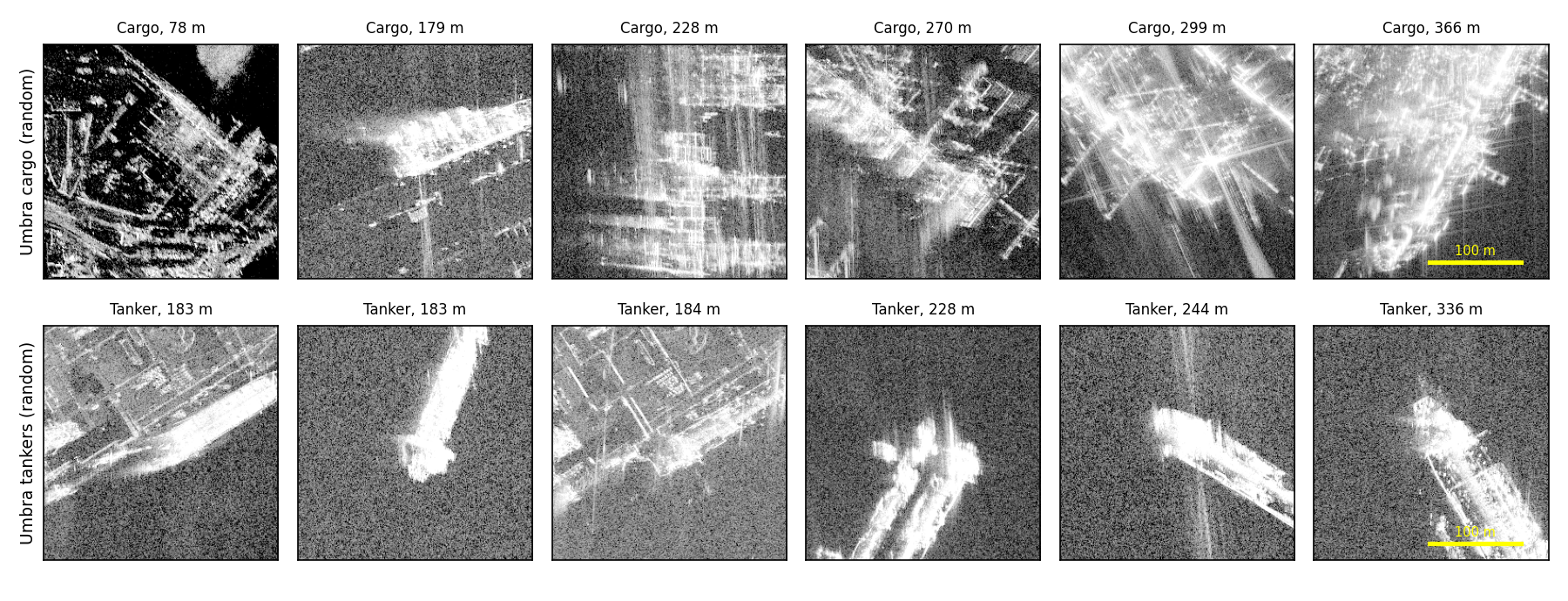}
\caption{\textbf{Typical Umbra ships at 1 m} (random vessels, one chip each, fixed seed, not selected by any model score; sorted by AIS length; centre 256 m of a north-up window, so the longest ships are cut off; yellow bar = 100 m). Row 1: cargo; row 2: tankers.}
\end{figure*}

\section{Discussion}

\textbf{What a dark-ship system can expect from Sentinel-1.} In open water, with length measured to about 10 m, the image adds a real 8--11 AUC points in familiar waters and in New York. That is useful. But the same model lost to length in Chesapeake, and the reason was a regional habit (where tankers anchor), not ship appearance. A system trained in one set of waters should not be trusted in another without a local check.

\textbf{Evaluation practice.} Each of the following changed a conclusion in this study: holding out regions (Chesapeake), reporting per region (pooled scores hid both the New York gain and the Chesapeake loss), testing length at the precision the application allows (exact AIS length overstates what is possible), and separating harbour from open water. We recommend all four for ship-typing studies.

\textbf{Exact length as a lookup.} Because ships are built in series, exact length identifies a design. Benchmarks that give models AIS length at test time measure sensor fusion, not image recognition.

\section{Limitations}

\begin{itemize}

\item
  Two classes only (Cargo, Tanker). Fishing, tug and passenger vessels are mostly too small to find reliably at 10 m (Section 3.3) and were not classified.
\item
  Coarse length is simulated by rounding AIS length, not measured from the image; real image-measured length also has biases (sidelobes and blur make bright ships look longer).
\item
  Harbour ships are excluded; at 10 m most of them cannot be found, and the results do not apply to them.
\item
  Chesapeake has only 59 tankers, so its confidence intervals are wide.
\item
  One image architecture (ResNet-18) and one training recipe.
\item
  Chip centring uses the brightest nearby point; for 2--3\% of US chips the moving ship lies outside the window. Some chips with no visible ship remain despite the ``found'' rule.
\item
  The Section 5 diagnosis is post hoc.
\item
  The high-resolution sets are small and mostly in ports.
\end{itemize}

\section{Conclusion}

For dark-ship typing on Sentinel-1, length is the strongest single cue, and exact AIS length overstates what the image-only setting can reach because it partly identifies ship designs. With realistically coarse length, the image adds substantial information in familiar waters and in one untouched region, but the gain reversed in a second untouched region with a different fleet and anchorage pattern. Image-based ship typing should be tested on held-out regions, reported per region, and compared with length at the precision the application allows.

\section*{Code and Data}
\addcontentsline{toc}{section}{Code and Data}

Code: github.com/mousashaya/sar-atr-study. The chip dataset with open-water, distance-to-land, navigation-status, ``found'' and product (GRD/SLC) flags will be released on Zenodo and Hugging Face. Sentinel-1 data: contains modified Copernicus Sentinel data (2024--2025), processed by ESA. US AIS: NOAA Office for Coastal Management (MarineCadastre.gov). Danish AIS: data from the Danish Maritime Authority, used in accordance with the conditions for the use of Danish public data. Umbra and Capella images: Umbra Open Data Program and Capella Space Open Data, both under CC BY 4.0 (\textcopyright{} Umbra Lab, Inc.; \textcopyright{} Capella Space Corp.).

\section*{Acknowledgment}
AI assistance (Claude, Anthropic) was used for code, analysis and drafting; the author checked all results and takes responsibility for the content.

\end{document}